\documentclass{article}
\usepackage{spconf,graphicx}
\usepackage{amsmath,amssymb,amsthm,mathtools}
\usepackage[T1]{fontenc}
\usepackage[utf8]{inputenc}
\usepackage{booktabs,array,multirow}
\usepackage{microtype}
\usepackage[normalem]{ulem}
\usepackage{capt-of}
\usepackage{comment}
\usepackage[table]{xcolor}
\usepackage{float}
\usepackage{placeins}

\usepackage{enumitem}
\setlist{nosep, leftmargin=14pt}

\usepackage{mwe} 

\usepackage[capitalize]{cleveref}
\newcommand{\compactdisplay}{%
  \setlength{\abovedisplayskip}{4pt plus 1pt minus 1pt}%
  \setlength{\belowdisplayskip}{4pt plus 1pt minus 1pt}%
  \setlength{\abovedisplayshortskip}{2pt}%
  \setlength{\belowdisplayshortskip}{3pt}%
}
\theoremstyle{remark}

\newcommand{\mat}[1]{\mathbf{#1}}
\newcommand{\bs}[1]{\boldsymbol{#1}}

\newcommand{\Lspline}{\bs \psi}
\newcommand{\Qspline}{\bs \phi}

\newcommand{\ScalFunc}{\bs \nu}

\newcommand{\PotenScal}{g}
\newcommand{\Fsig}{F}
\newcommand{\gradPotenScal}{\nabla\!\PotenScal}
\newcommand{\norm}[2][]{\left\lVert #2\right\rVert_{#1}}

\def\W{\mat W}

\def\zero{\mat 0}

\def\c{\bs c}
\def\e{\bs e}
\def\h{\bs h}

\def\n{\bs n}

\def\r{\bs r}

\def\hbar{\bs{\bar{h}}}

\newcommand{\cC}{\mathcal{C}}
\newcommand{\cD}{\mathcal{D}}

\newcommand{\cP}{\mathcal{P}}

\newcommand{\Avol}{\mat{A}}

\newcommand{\hvol}{\h}

\newcommand{\hvolAst}{\hvol^\ast}
\newcommand{\cvol}{\c}
\newcommand{\nvol}{\n}
\newcommand{\Den}{\cD}

\newcommand{\gradf}{\nabla\!f}

\newcommand{\Dsig}{\Den_\sigma}

\renewcommand{\leq}{\leqslant}

\renewcommand{\geq}{\geqslant}

\title{Trained Spatiotemporal Regularization for Perfusion MRI Deconvolution}

\name{Debarghya Nandi, Trishit Mukherjee, Kunal N. Chaudhury\thanks{This work was supported by grant ANRF/ARG/2025/00696/ENS from Government of India.}}
\address{Indian Institute of Science}
\makeatletter
\renewcommand{\section}{%
  \@startsection{section}{1}{\z@}%
  {-2.5ex plus -0.7ex minus -0.2ex}%
  {1.1ex plus 0.2ex}%
  {\normalfont\large\bfseries}%
}
\makeatother
\begin{document}
%
\maketitle
\begin{abstract}
In dynamic susceptibility contrast MRI, cerebral perfusion is estimated by deconvolving tissue concentration curves using an arterial input function (AIF). This is an ill-conditioned inverse problem that is commonly addressed using regularization.  Motivated by advances in denoiser-driven regularization, we propose using a trained denoiser to exploit spatiotemporal correlations in tissue impulse responses. The denoiser is trained independently of the AIF-based forward model, and its residual defines the gradient of a smooth, strongly convex regularizer. We incorporate this regularizer into a model-based reconstruction framework and enforce nonnegativity of tissue responses. The resulting variational problem has a unique minimizer, which can be recovered using projected gradient descent with guaranteed linear convergence. We evaluate the method on held-out synthetic perfusion data generated from bi-exponential and pharmacokinetic models. In the nominal-AIF comparison against the reconstruction baselines, our method achieves the lowest CBF, CBV, MTT, and tissue-response NRMSE errors for both response families. Unlike the end-to-end-trained baseline, it maintains reconstruction accuracy across varying AIFs without retraining or parameter retuning.
\end{abstract}

\section{Introduction}
\label{sec:intro}

Cerebral perfusion characterizes the delivery of blood to brain
tissue and provides important information about tissue viability
and vascular function. In dynamic susceptibility contrast (DSC)
MRI, cerebral blood flow (CBF), cerebral blood volume (CBV), and
mean transit time (MTT) are derived from the tissue impulse
response, making its accurate recovery important. 
Under the indicator-dilution model, the tissue contrast concentration at voxel $\r$ and time $t$ is given by
\begin{equation}
c_{\r}(t)
=
\int_0^t a(\tau)h_{\r}(t-\tau)\,d\tau
+n_{\r}(t),
\label{eq:perfusion_model}
\end{equation}
where $a(t)$ is the arterial input function (AIF),
$c_{\r}(t)$ is the tissue concentration curve,
$h_{\r}(t)$ is the tissue impulse response, and
$n_{\r}(t)$ represents measurement noise~\cite{ostergaard1996high}.

Discretizing~\eqref{eq:perfusion_model} in time and stacking the equations across all voxels gives
\begin{equation}
\cvol=\Avol\hvol+\nvol,
\label{eq:discrete_model}
\end{equation}
where $\hvol$, $\cvol$, and $\nvol$ are the stacked tissue responses, concentrations, and noise, and $\Avol$ applies discrete temporal convolution
with the AIF independently at each voxel.

The AIF, and hence $\Avol$ in~\eqref{eq:discrete_model}, is assumed known, while $\cvol$ is measured. 
The goal is to recover the unknown tissue responses $\hvol$. 
This deconvolution is ill-conditioned, as small singular values of $\Avol$ amplify measurement noise.
SVD-based methods address this through truncation, with oSVD using a block-circulant formulation to reduce sensitivity to bolus-arrival delay~\cite{wu2003osvd}.
However, these methods operate voxelwise and ignore spatial correlations. Spatiotemporal regularization exploits correlations across voxels and time (Frindel-ST)~\cite{frindel2014spatiotemporal}.

Learning-based approaches have also been explored. 
For example, physics-informed neural networks estimate tissue responses at individual voxels~\cite{rotkopf2024physics}, while SPINNED learns a deconvolution mapping using simulated AIFs and tissue responses~\cite{asaduddin2024spinned}.
However, learned reconstruction networks can be sensitive to mismatches between the forward models used during training and inference~\cite{pramanik2023adamodl}.

A more flexible approach is to keep the forward model explicit and train the regularizer independently.
Model-based reconstruction provides a natural framework for this separation by solving the variational problem
\begin{equation}
\min_{\hvol}\; f(\hvol)+\lambda g(\hvol), \quad
f(\hvol):=\frac{1}{2}\norm[2]{\Avol\hvol-\cvol}^{2},
\label{eq:variational_problem}
\end{equation}
where $f$ is the data-fidelity term, $g$ is a regularizer, and $\lambda>0$ controls regularization. 
Classically, $g$ is a hand-crafted regularizer such as total variation (TV). 
More recently, Plug-and-Play (PnP) and Regularization by Denoising (RED) methods have used trained denoisers to incorporate prior information, either implicitly or through an explicit regularizer $g$.
They have shown promising results in deblurring, superresolution, MRI, and CT~\cite{romano2017little,goujon_learning_2024,sinha2026stabilizing}.

Following the RED principle~\cite{romano2017little}, we propose a perfusion deconvolution method that uses a trained denoiser to capture spatiotemporal correlations in $\hvol$.
The denoiser is trained independently of the AIF-based forward model, allowing its use across different forward models.
We construct the regularizer $g$ in~\eqref{eq:variational_problem} from the denoising residual, ensuring that $g$, and hence $f+\lambda g$, is strongly convex.
We enforce nonnegativity of $\hvol$ and solve the resulting problem using projected gradient descent, with guaranteed convergence to its unique minimizer.

On synthetic test data, RED-CCD achieves
$h$-NRMSEs of $0.098/0.166$ (bi-exponential/
pharmacokinetic), outperforming RED-TV ($0.135/0.220$)
~\cite{rudin1992tv}, RED-BM4D ($0.174/0.200$)
~\cite{maggioni2013bm4d}, and Frindel-ST
($0.115/0.233$)~\cite{frindel2014spatiotemporal}.
It also remains robust to AIF variations, maintaining reconstruction 
accuracy without retraining.

\section{Denoiser-Driven Regularization}
\label{sec:method}

Our goal is to construct a denoiser-based regularizer that captures spatiotemporal correlations while ensuring convergence of the reconstruction algorithm.
Following RED~\cite{romano2017little}, we use the residual of a trainable denoiser $\Dsig$, where $\sigma$ controls the denoising strength.
Since an arbitrary denoising residual need not be a gradient, we construct a smooth, strongly convex regularizer whose scaled gradient defines the denoising residual.
The construction combines a convolutional operator for spatiotemporal filtering, trainable splines for nonlinear processing, and a quadratic term for strong convexity. 
Specifically, we define
\begingroup
\compactdisplay
\begin{equation*}
\PotenScal(\hvol)
=
\bigl\langle\e,
\ScalFunc(\sigma)^{-2}
\Qspline\bigl(\ScalFunc(\sigma)\W\hvol\bigr)
\bigr\rangle
+\frac{\tau}{2}\norm[2]{\hvol}^{2},
\end{equation*}
\endgroup
where $\e$ is the all-ones vector, $\ScalFunc(\sigma)$ is a learned positive diagonal
operator that depends on $\sigma$, and $\Qspline$ is a componentwise antiderivative of the trainable continuous piecewise-linear spline $\Lspline$.
We constrain the spline slopes to $[0,1]$, making $\Lspline$ monotone and nonexpansive.
Consequently, $\Qspline$ is convex and $1$-smooth.\footnote{
A differentiable function is $L$-smooth if its gradient
is Lipschitz continuous with constant at most $L$.}
The chain rule gives
\begingroup
\compactdisplay
\begin{equation*}
\gradPotenScal(\hvol)
=
\W^{\top}\ScalFunc(\sigma)^{-1}
\Lspline\bigl(\ScalFunc(\sigma)\W\hvol\bigr)
+\tau\hvol.
\end{equation*}
\endgroup
We define the denoiser as
\begingroup
\compactdisplay
\begin{equation}
\Dsig(\hvol) = \hvol-\gamma\gradPotenScal(\hvol),
\label{eq:ccd}
\end{equation}
\endgroup
so that its residual $\hvol-\Dsig(\hvol)$ is the scaled gradient of $\PotenScal$.
Following~\cite{sinha2026stabilizing}, we set $\gamma=(1+2\tau)^{-1}$, which leads to a simple step-size bound for the reconstruction algorithm.

To capture spatiotemporal correlations, the linear
operator $\W$ comprises three $3\times3\times3$
convolutional stages with channels
$1\!\rightarrow\!4\!\rightarrow\!8\!\rightarrow\!64$.
Although DSC-MRI data have dimensions $(x,y,z,t)$,
our synthetic data have $z=1$, so the convolutions
operate along $(x,y,t)$.
The operator $\ScalFunc(\sigma)$ adapts the spline
responses channelwise to the denoising
strength~\cite{goujon_learning_2024}.

We constrain $\tau>0$ and use the nonexpansive convolutional reparameterization of~\cite{sinha2026stabilizing} to enforce the spectral norm bound $\norm[2]{\W}\leq1$.
The spline constraints make the first term of $\PotenScal$ convex, while the quadratic term makes $\PotenScal$ strongly convex with modulus $\tau$.
Since $\norm[2]{\W}\leq1$, the first term is $1$-smooth and the quadratic term is $\tau$-smooth.
Therefore, $\PotenScal$ is $(1+\tau)$-smooth.

The parameters of $\W$, $\Lspline$, $\ScalFunc$, and $\tau$ are trained to recover clean volumes from Gaussian-corrupted
inputs using a standard MSE denoising loss~\cite{sinha2026stabilizing}, with noise levels sampled uniformly from $[0,25]/255$. 
As is standard in denoiser-driven regularization, training is performed independently of the forward model.

We incorporate the scaled regularizer $\gamma\PotenScal$ into~\eqref{eq:variational_problem} and enforce nonnegativity of tissue responses by solving
the constrained problem
\begingroup
\compactdisplay
\begin{equation}
\min_{\hvol}\;
\Fsig(\hvol)+\iota_{\cC}(\hvol), 
\quad
\Fsig:=f+\lambda\gamma\PotenScal,
\label{eq:nonnegative_problem}
\end{equation}
\endgroup
where $\cC=\{\hvol:\hvol\geq\zero\}$ is the closed nonnegative
orthant and $\iota_{\cC}$ is its indicator function.
Applying forward-backward splitting to \eqref{eq:nonnegative_problem} and using the residual representation~\eqref{eq:ccd} yields the projected
gradient descent update
\begingroup
\compactdisplay
\begin{equation}
\hvol_{k+1}
=
\cP_{\cC}\Bigl(
\hvol_k-\alpha\bigl(
\gradf(\hvol_k)
+\lambda(\hvol_k-\Dsig(\hvol_k))
\bigr)
\Bigr),
\label{eq:red_ccd_update}
\end{equation}
\endgroup
where $\cP_{\cC}$ is the projection onto $\cC$, which sets negative entries to zero and leaves nonnegative entries unchanged.
In the rest of the paper, we refer to this as RED-CCD.

Since $\PotenScal$ is strongly convex and smooth, $\Fsig$ is $\mu$-strongly convex and $L$-smooth, with $\mu=\lambda\gamma\tau$ and $L=\norm[2]{\Avol}^{2}+\lambda\gamma(1+\tau)$.
Thus, problem~\eqref{eq:nonnegative_problem} has a unique minimizer $\hvolAst$.
For $0<\alpha\leq2/(\norm[2]{\Avol}^{2}+\lambda)$, the gradient descent step in~\eqref{eq:red_ccd_update}, before projection, is contractive~\cite[Lemma~2]{sinha2026stabilizing}.
Since projection is nonexpansive and $\hvolAst$ is a fixed point of the projected update, the contraction mapping theorem guarantees global linear convergence of~\eqref{eq:red_ccd_update} to $\hvolAst$.
This guarantee crucially relies on the gradient parameterization and its constraints, and need not hold for arbitrary denoisers such as BM4D.

\section{Experiments}
\label{sec:experiments}

We compare RED-CCD with oSVD (20\% relative singular-value cutoff), Frindel-ST, and a physics-informed neural network (PINN).
To assess the benefit of our trained denoiser, we replace it with the classical TV and the more powerful BM4D denoisers~\cite{rudin1992tv,maggioni2013bm4d} within the same RED reconstruction framework; we refer to these variants as RED-TV and RED-BM4D.
As in RED-CCD, nonnegativity is enforced
during RED-TV reconstruction.
Finally, we compare with a SPINNED-style network trained on the nominal AIF to assess generalization to delayed and broad AIFs without retraining or retuning.

\begin{figure*}[!t]
\centering
\includegraphics[width=0.49\textwidth]{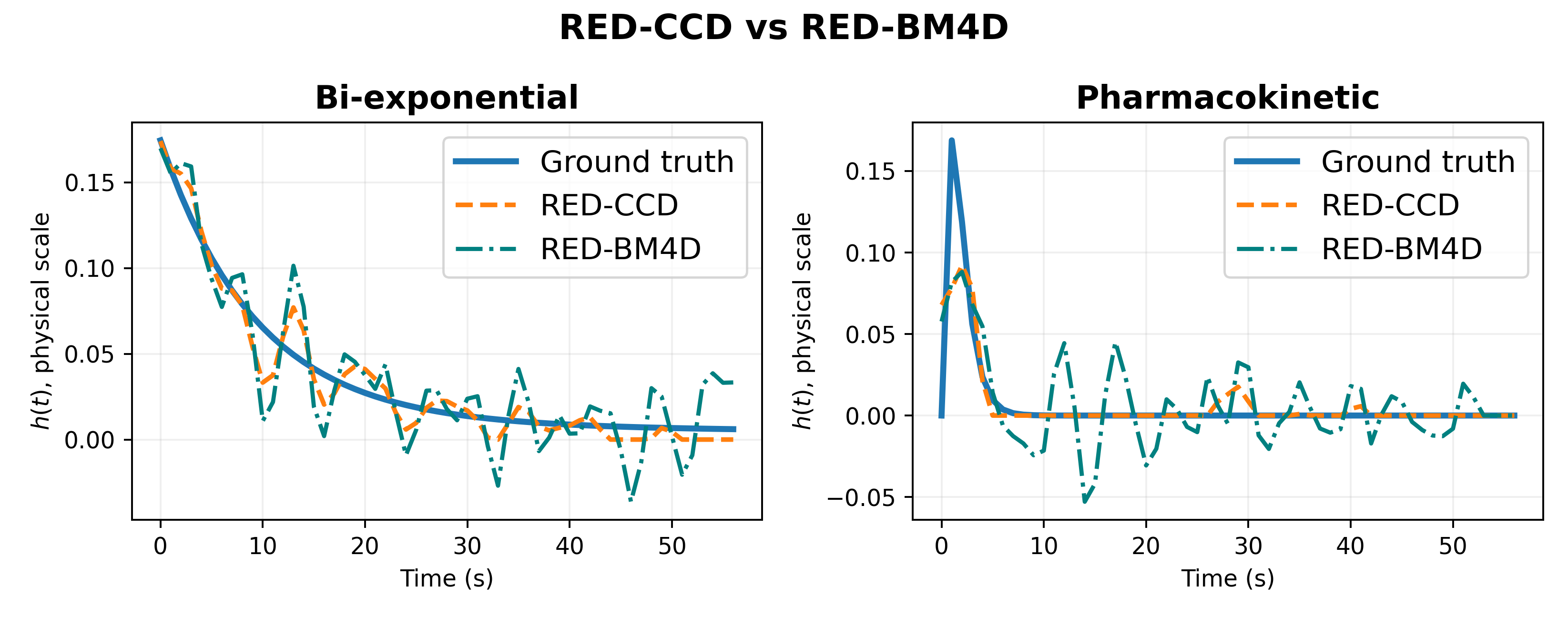}
\hfill
\includegraphics[width=0.49\textwidth]{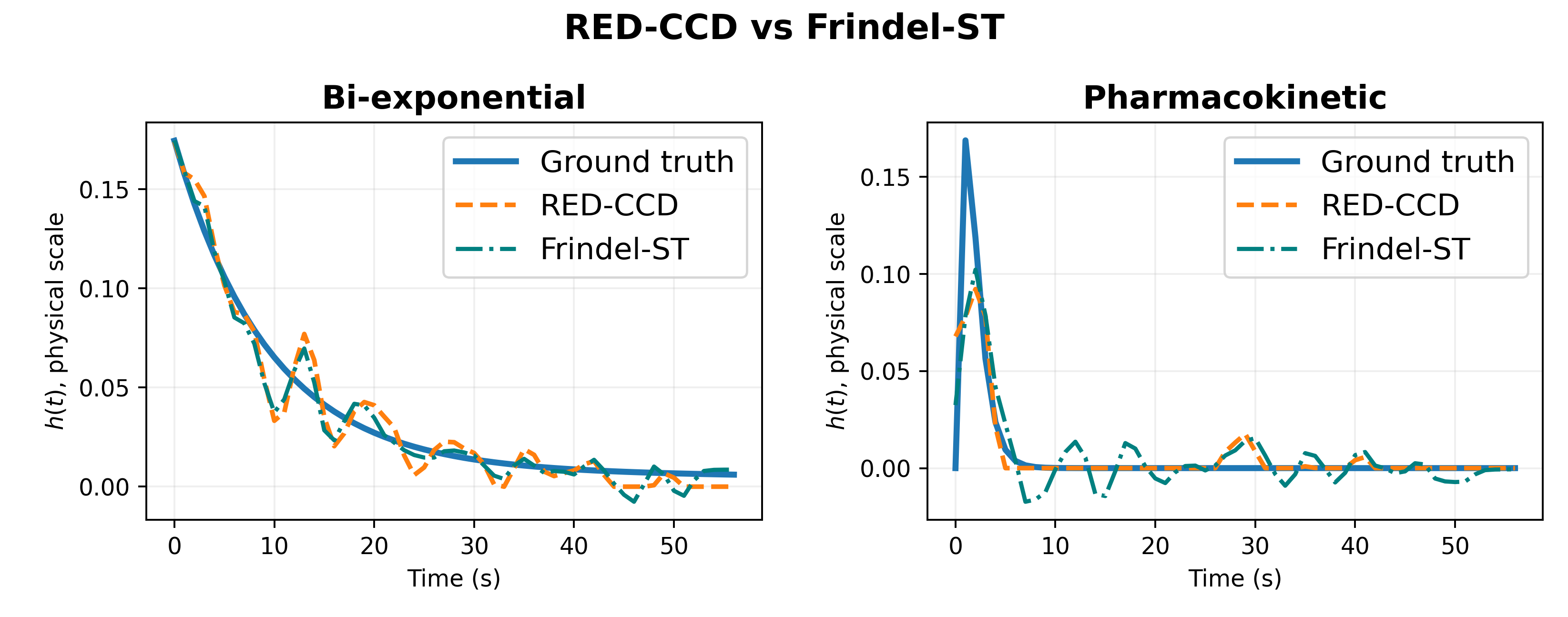}

\par\vspace{-5pt}

\includegraphics[width=0.49\textwidth]{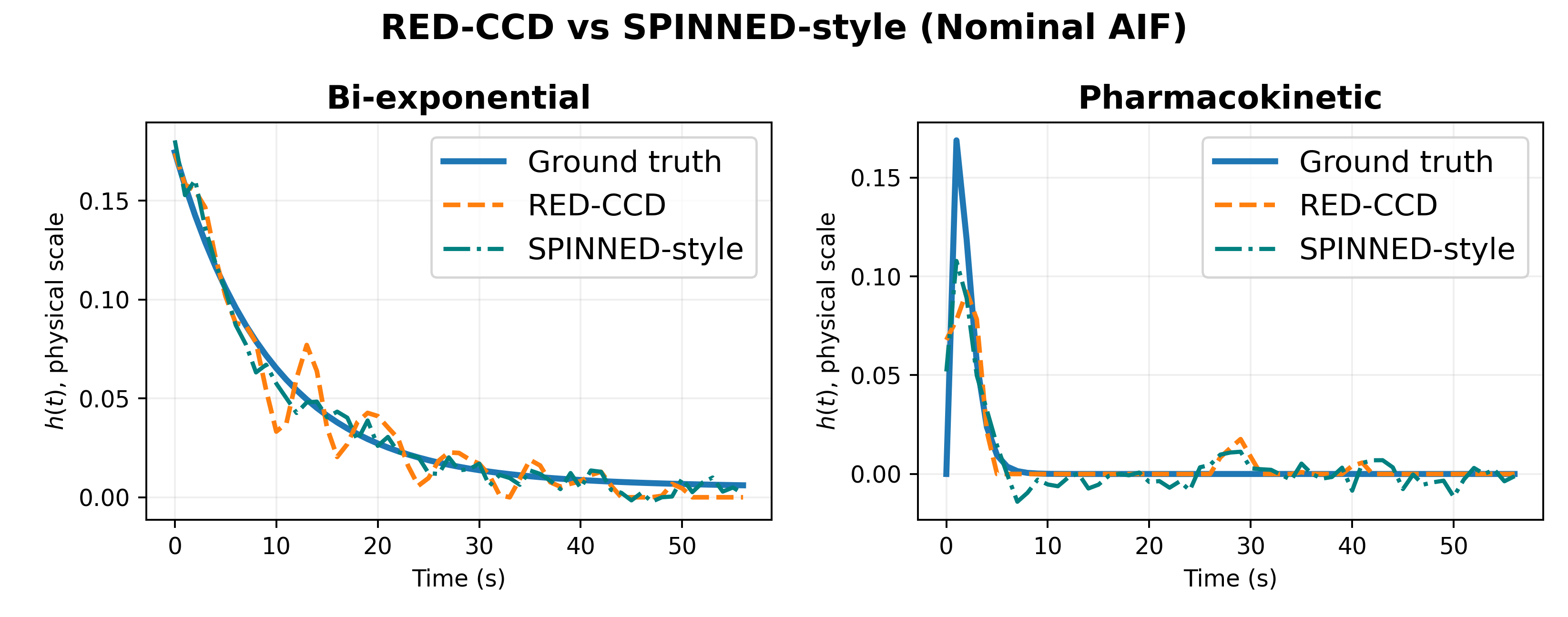}
\hfill
\includegraphics[width=0.49\textwidth]{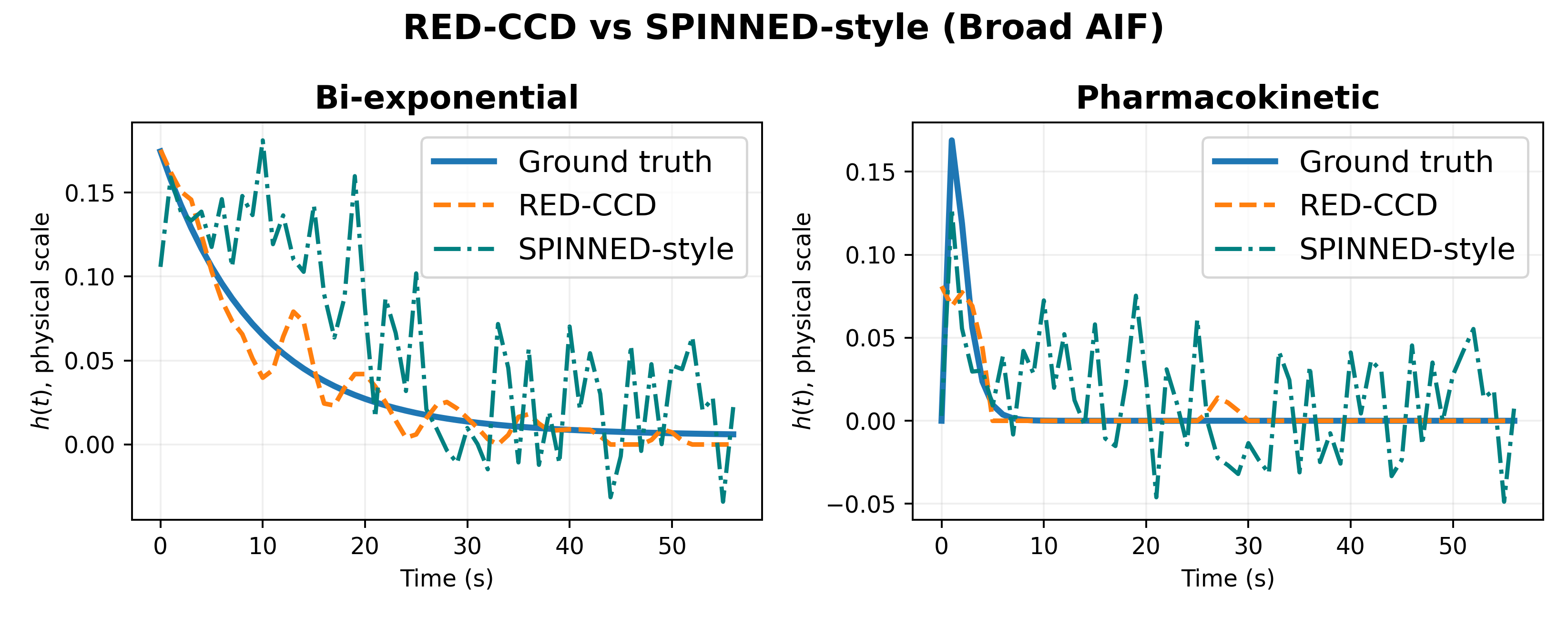}

\vspace{-4pt}

\caption{Representative tissue-response reconstructions.
Top: RED-CCD exhibits fewer oscillations than RED-BM4D
and Frindel-ST.
Bottom: RED-CCD compared with SPINNED-style under nominal and broad AIFs. Under the broad AIF, SPINNED-style exhibits substantial oscillations, while RED-CCD remains stable.}
\label{fig:baseline_curves}
\end{figure*}

\newcommand{\Best}[1]{\ensuremath{\boldsymbol{#1}}}
\newcommand{\Second}[1]{\ensuremath{\underline{#1}}}


\begin{table}[t]
\centering

\caption{Family-wise reconstruction errors under the
nominal AIF (mean $\pm$ standard deviation across
test cases). Best and second-best results are
bold and underlined, respectively.}

\label{tab:synthetic_results}
\scriptsize
\setlength{\tabcolsep}{2pt}
\renewcommand{\arraystretch}{0.94}
\resizebox{\linewidth}{!}{%
\begin{tabular}{lcccc}
\toprule
Method & CBF $\downarrow$ & CBV $\downarrow$
& MTT $\downarrow$ & $h$-NRMSE $\downarrow$ \\
\midrule

\multicolumn{5}{c}{\textit{Bi-exponential}} \\

RED-CCD
& \Best{6.51\pm0.87}
& \Best{3.22\pm0.49}
& \Best{7.93\pm0.30}
& \Best{0.098\pm0.001} \\

\rowcolor{gray!16}
RED-TV
& \Second{7.59\pm0.90}
& \Second{4.52\pm0.72}
& \Second{11.00\pm0.27}
& $0.135\pm0.002$ \\

RED-BM4D
& $7.64\pm2.08$
& $22.44\pm3.34$
& $23.47\pm0.90$
& $0.174\pm0.002$ \\

\rowcolor{gray!16}
Frindel-ST
& $7.65\pm1.50$
& $8.55\pm1.55$
& $13.83\pm0.58$
& \Second{0.115\pm0.002} \\

oSVD (20\%)
& $42.71\pm1.26$
& $7.00\pm0.69$
& $89.24\pm4.18$
& $0.423\pm0.003$ \\

\rowcolor{gray!16}
PINN
& $52.25\pm0.91$
& $40.65\pm1.78$
& $37.81\pm1.46$
& $0.373\pm0.003$ \\

\midrule
\multicolumn{5}{c}{\textit{Pharmacokinetic}} \\

RED-CCD
& \Best{13.50\pm3.52}
& \Best{2.82\pm1.45}
& \Best{17.75\pm0.64}
& \Best{0.166\pm0.003} \\

\rowcolor{gray!16}
RED-TV
& $15.17\pm3.98$
& \Second{3.12\pm1.82}
& \Second{20.73\pm0.80}
& $0.220\pm0.003$ \\

RED-BM4D
& \Second{13.88\pm8.97}
& $24.37\pm8.60$
& $35.14\pm1.51$
& \Second{0.200\pm0.002} \\

\rowcolor{gray!16}
Frindel-ST
& $14.21\pm7.98$
& $9.18\pm4.83$
& $25.33\pm0.97$
& $0.233\pm0.003$ \\

oSVD (20\%)
& $26.42\pm1.89$
& $7.62\pm3.33$
& $67.74\pm3.08$
& $0.345\pm0.004$ \\

\rowcolor{gray!16}
PINN
& $48.77\pm0.47$
& $27.59\pm1.32$
& $59.50\pm1.68$
& $0.450\pm0.003$ \\

\bottomrule
\end{tabular}}
\end{table}


\begin{table}[t]
\centering
\caption{Reconstruction performance across nominal,
delayed, and broad AIFs without retraining or
parameter retuning. Best results are in bold.}
\vspace{0.25em}
\label{tab:aif_generalization}
\scriptsize
\setlength{\tabcolsep}{2pt}
\renewcommand{\arraystretch}{0.95}
\resizebox{\linewidth}{!}{%
\begin{tabular}{llcccc}
\toprule
AIF & Method & CBF $\downarrow$ & CBV $\downarrow$
& MTT $\downarrow$ & $h$-NRMSE $\downarrow$ \\
\midrule

& RED-CCD
& $10.01\pm4.34$
& \Best{3.02\pm1.09}
& $12.84\pm4.95$
& $0.132\pm0.034$ \\

\rowcolor{gray!16}
\multirow{-2}{*}{Nominal}
& SPINNED-style
& \Best{8.85\pm2.49}
& $4.33\pm2.12$
& \Best{9.78\pm0.58}
& \Best{0.092\pm0.012} \\

\midrule

& RED-CCD
& \Best{10.03\pm4.53}
& \Best{3.12\pm1.12}
& \Best{12.79\pm4.89}
& \Best{0.132\pm0.034} \\

\rowcolor{gray!16}
\multirow{-2}{*}{Delayed}
& SPINNED-style
& $30.93\pm11.85$
& $63.61\pm14.24$
& $124.34\pm16.34$
& $0.775\pm0.055$ \\

\midrule

& RED-CCD
& \Best{11.55\pm4.88}
& \Best{2.69\pm0.67}
& \Best{15.12\pm6.61}
& \Best{0.158\pm0.048} \\

\rowcolor{gray!16}
\multirow{-2}{*}{Broad}
& SPINNED-style
& $27.72\pm12.30$
& $109.22\pm14.73$
& $151.90\pm11.04$
& $0.579\pm0.023$ \\

\bottomrule
\end{tabular}}
\end{table}

\textbf{Dataset.}
Synthetic DSC-MRI data are generated following the
simulation framework of~\cite{giacalone2017robustness},
using reported hemodynamic distributions for gray matter,
white matter, and ischemic core, with geometrically
simulated compact and fragmented lesions.
Bi-exponential and pharmacokinetic tissue
responses~\cite{pizzolato2015perfusion} are temporally
scaled to match the sampled MTT and amplitude-scaled
according to CBF to obtain $h_{\r}(t)$.

Using a gamma-variate AIF $a(t)$, we first generate
clean concentration curves from~\eqref{eq:discrete_model}
with $\nvol=\zero$. To simulate DSC-MRI acquisition,
we convert these curves to MR signals and add Gaussian
noise:
\begingroup
\compactdisplay
\[
S_{\r}(t)=S_0\exp\big(-\kappa\,\mathrm{TE}\,c_{\r}(t)\big)
+\eta_{\r}(t),
\]
\endgroup
where $\eta_{\r}(t)\sim\mathcal{N}(0,\sigma_S^2)$,
$S_0$ is the baseline signal, $\mathrm{TE}$ is the
echo time, $\kappa$ is the concentration-to-relaxation
scaling factor, and $\sigma_S$ is the noise standard
deviation.
The simulation uses $S_0=200$, $\mathrm{TE}=50$~ms,
and $\sigma_S=2$, with $\kappa$ chosen to produce
a $40\%$ peak signal decrease.
We then convert the noisy MR signals back to
concentration curves using the inverse of the
exponential signal model.

We generate 512 training, 128 validation, and 120 test
samples, with equal numbers of bi-exponential and
pharmacokinetic responses in each set. Each sample
consists of a $66\times77$ spatial slice with a
time series of 57 measurements at each voxel,
sampled at 1~s intervals.

To evaluate sensitivity to AIF variations,
we consider three gamma-variate AIFs,
specified by arrival time $d$, relative peak
time $t_{\max}$, and shape parameter
$\alpha_{\mathrm{AIF}}$: nominal $(3,4.5,3)$,
delayed $(5,4.5,3)$, and broad $(3,6,2)$.
For each AIF, we regenerate the measurements
using the corresponding $\Avol$, keeping the
ground-truth responses and MR-signal noise
realizations fixed. No retraining or parameter
retuning is performed.

\textbf{Evaluation.}
Hyperparameters are tuned using nominal-AIF
validation data. We select
$(\lambda,\sigma)=(1.6,1/255)$ for RED-CCD,
$(\lambda,w)=(0.6,0.01)$ for RED-TV, and
$(\lambda,\sigma)=(0.2,0.06)$ for RED-BM4D.
Frindel-ST uses validated temporal and spatial
regularization weights $(0.01,0.01)$.
For numerical implementation, all RED variants
use $\alpha=0.95/(\|\Avol\|_2^2+\lambda)$,
where $\Avol$ is the normalized forward operator,
with at most 5000 iterations and a relative
stopping tolerance of $10^{-5}$.
Regularization parameters remain fixed across AIFs.

We compute CBF (mL/100g/min) and CBV (mL/100g) from the estimated tissue responses as
\begingroup
\compactdisplay
\begin{equation*}
\mathrm{CBF}_{\r}=60 \, \max_t \, \hat h_{\r}^{+}(t),
\qquad
\mathrm{CBV}_{\r}=\int_0^T \! \hat h_{\r}^{+}(t)\,dt,
\end{equation*}
\endgroup
where $\hat h_{\r}^{+}$ denotes the nonnegative
part of the estimated response in mL/(100g$\cdot$s),
and $T=56$~s. 
MTT (s) is then computed as
$\mathrm{MTT}_{\r}
=60\,\mathrm{CBV}_{\r}/\mathrm{CBF}_{\r}$.
We measure perfusion-parameter errors using the mean voxel-wise absolute relative error:
\begingroup
\compactdisplay
\begin{equation*}
\mathrm{AbsRel}(p)
=\frac{100}{|\Omega|}
\sum_{\r\in\Omega}
\frac{|p_{\r}-p_{\r}^{\mathrm{GT}}|}
{|p_{\r}^{\mathrm{GT}}|},
\end{equation*}
\endgroup
where $\Omega$ contains all brain voxels (gray matter,
white matter, and ischemic core), $p$ denotes either
CBF, CBV, or MTT, and $p_{\r}$ and
$p_{\r}^{\mathrm{GT}}$ denote the estimated and
ground-truth values at voxel $\r$, respectively.
Tissue-response error is measured by
$\mathrm{NRMSE}_{h}=
\|\hat{\hvol}-\hvol\|_2/\|\hvol\|_2$,
where $\hat{\hvol}$ is the reconstructed response.

\begin{figure}[!t]
\centering
\includegraphics[width=\columnwidth]{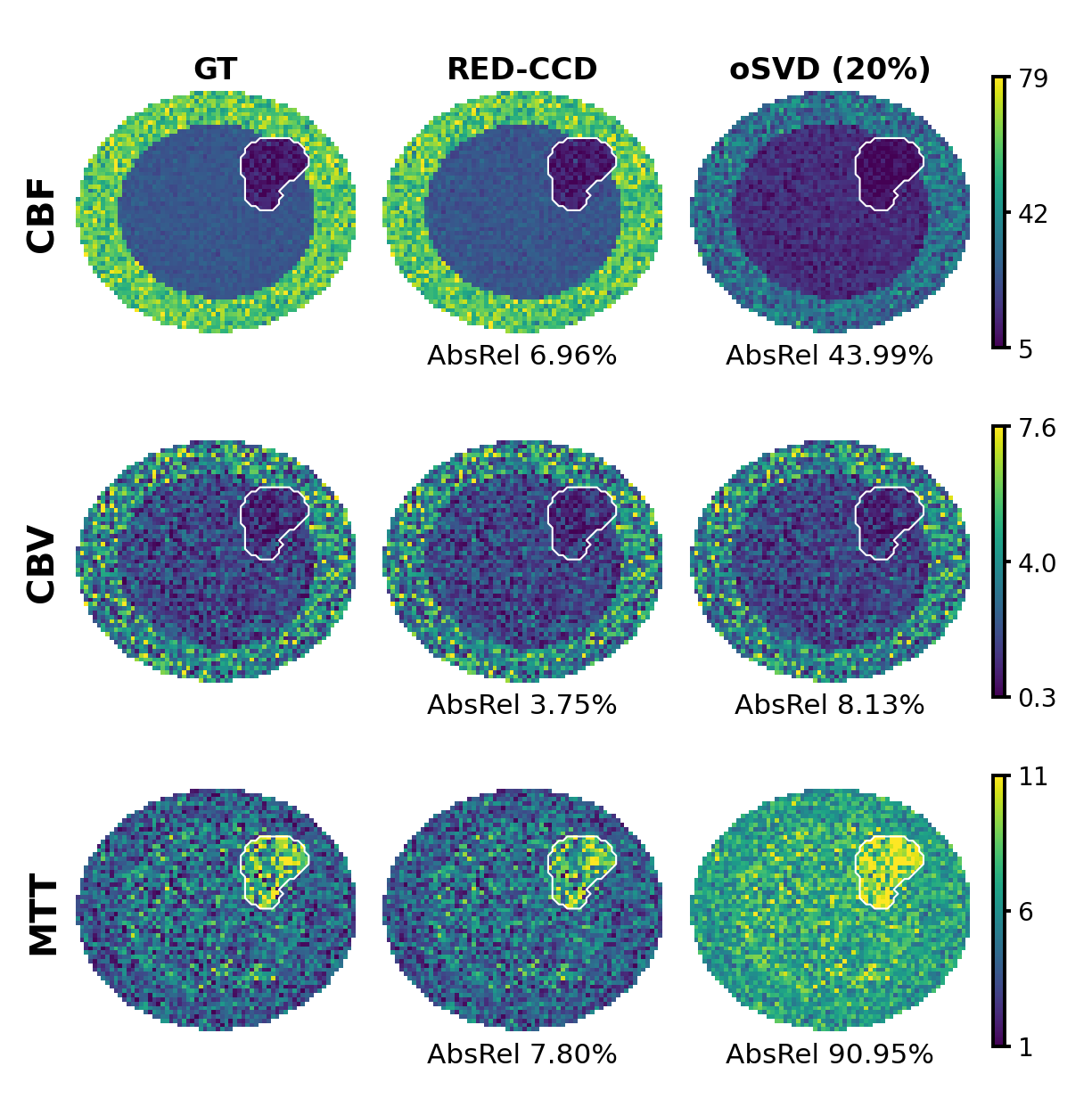}
\caption{Reconstructed perfusion maps versus ground truth.
RED-CCD closely matches the ground truth, whereas oSVD underestimates CBF and overestimates MTT. 
All maps within each row use the same color scale.}
\label{fig:perfusion_maps}
\end{figure}


\textbf{Results and Discussion.}
As shown in~\Cref{tab:synthetic_results}, RED-CCD
achieves the lowest CBF, CBV, MTT, and $h$-NRMSE
errors for both response families.
For pharmacokinetic responses, it reduces MTT error
to $17.75\%$ versus $20.73\%$ for RED-TV, and
$h$-NRMSE to $0.166$ versus $0.200$ for RED-BM4D.
These results highlight the benefit of the trained
regularizer over classical denoisers within RED. RED-CCD also outperforms Frindel-ST, oSVD, and PINN across
all four error metrics for both response families.


\Cref{tab:aif_generalization} shows that SPINNED-style performs
better under the nominal AIF but degrades under delayed and
broad AIFs, whereas RED-CCD maintains $h$-NRMSEs of
$0.132/0.132/0.158$ without retraining or retuning,
demonstrating robustness to forward-model changes.

\Cref{fig:baseline_curves} shows fewer oscillations
with RED-CCD than RED-BM4D, Frindel-ST and greater robustness
than SPINNED-style under the broad AIF.
The perfusion maps in~\Cref{fig:perfusion_maps}
show closer agreement with the ground truth,
whereas oSVD underestimates CBF and overestimates MTT.

\section{Conclusion}

We introduced RED-CCD, a model-based perfusion
deconvolution method combining an explicit AIF-based
forward model with a trained spatiotemporal regularizer.
The strongly convex formulation ensures nonnegative
tissue responses and guarantees global linear convergence.
On synthetic data, RED-CCD outperforms classical
baselines across both response families and remains
robust to AIF variations without retraining.
Validation on real DSC-MRI data remains an important
direction for future work.

\vspace{-2pt}
\section{Compliance with Ethical Standards}
\vspace{-2pt}
Being a simulation study, no ethical approval was required.

\vspace{-2pt}
\makeatletter
\let\oldthebibliography\thebibliography
\renewcommand{\thebibliography}[1]{%
  \oldthebibliography{#1}%
  \small
}
\makeatother

\begingroup
\normalsize
\bibliographystyle{IEEEbib}
\bibliography{refs}
\endgroup

\end{document}